%% file: main.tex
\pdfoutput=1
\documentclass{article}

\usepackage{microtype}
\usepackage{graphicx}
\usepackage{makecell}
\usepackage{subcaption}
\usepackage{booktabs}
\usepackage{tabularx}
\usepackage[titletoc]{appendix}
\usepackage{hyperref}

\usepackage[preprint]{icml2026}

\usepackage{amsmath}
\usepackage{amssymb}
\usepackage{mathtools}
\usepackage{amsthm}
\usepackage[capitalize,noabbrev]{cleveref}

\theoremstyle{plain}
\newtheorem{theorem}{Theorem}[section]
\newtheorem{proposition}[theorem]{Proposition}

\theoremstyle{definition}

\newcommand{\tend}{\texttt{{<}|im\_end|{>}}}

\begin{document}

\twocolumn[
  \icmltitle{Quantized Models That Think Too Long: A Think-Budget Remedy for Speedup Dilution}
  
  \icmlsetsymbol{corr}{$\dagger$}

  \begin{icmlauthorlist}
    \icmlauthor{Wenwu Fan}{huawei,corr}
    \icmlauthor{Yizhe Yang}{huawei}
    \icmlauthor{Sihao Wang}{huawei}
    \icmlauthor{Juan Chen}{huawei}
    \icmlauthor{Chengguang Zou}{huawei}
    \icmlauthor{Liangsheng Zhu}{huawei,corr}
  \end{icmlauthorlist}

  \icmlaffiliation{huawei}{Computing Product Line, Huawei}

  \icmlcorrespondingauthor{Wenwu Fan}{fanwenwu1@huawei.com}

  \vskip 0.1in

  \begin{center}
    {\large \textit{Computing Product Line, Huawei}}
  \end{center}

  \vskip 0.3in
]

\begingroup
\renewcommand{\thefootnote}{\fnsymbol{footnote}}
\renewcommand{\thefootnote}{\fnsymbol{footnote}}
\footnotetext[2]{Corresponding author: \url{fanwenwu1@huawei.com}.}
\endgroup

\printAffiliationsAndNotice{}

\begin{abstract}
Aggressive quantization (e.g., 4-bit weight-plus-activation) promises faster inference through reduced compute and memory access. In reasoning models, however, part of that gain is offset. Quantized models reason longer on hard problems, and extra tokens erode the benefit of cheaper decoding. We trace this speedup dilution to the termination delay: quantization makes the thinking terminator less likely to be selected at the transition point. Reasoning then runs longer, sometimes to truncation, offsetting the compute savings. From this diagnosis, we derive a minimal deployment recipe, \emph{Think-Budget + No-Rep} (\textbf{TN}), which requires no retraining and no change to the weights, and which governs when the model switches to answering. Across two model families (W4A4 Qwen3.6-27B and DeepSeek-V4-Flash), the recipe cuts thinking length by 24--43\% and delivers an estimated 1.31--1.77$\times$ decoding speedup while accuracy stays the same or improves.
\end{abstract}

\input{introduction}
\input{artifact}
\input{mechanism}
\input{method}
\input{experiments}
\input{conclusion}

\bibliography{reference}
\bibliographystyle{icml2026}

\end{document}

%% file: introduction.tex
\section{Introduction}
\label{sec:intro}

Large language models are growing rapidly in size, with leading reasoning models such as DeepSeek-V4-Flash reaching 284 billion parameters and million-token context windows~\citep{deepseekai2026v4}. Reasoning traces of this scale emerged from chain-of-thought prompting~\citep{wei2022cot} and large-scale reinforcement learning~\citep{deepseekai2025r1}, and are now standard in frontier models~\citep{openai2024o1}. Deploying such models within hardware limits, for both memory footprint and decoding speed, relies on low-bit quantization~\citep{dettmers2022llmint8}. GPTQ uses approximate second-order information for layer-wise weight quantization~\citep{frantar2022gptq}. AWQ protects salient weight channels identified by activation statistics~\citep{lin2023awq}, and SmoothQuant migrates quantization difficulty from activations to weights~\citep{xiao2023smoothquant}. More recent methods push precision below 4 bits by rotating outliers out of the activations~\citep{ashkboos2024quarot,egiazarian2024compressed}, or by quantizing both weights and activations for faster serving~\citep{zhao2024atom}. These methods reduce memory or compute costs while preserving model quality, and have been adopted in production serving stacks~\citep{kwon2023vllm}. In such deployments, however, latency is governed by both the cost of each token and how many tokens each response takes. The latter factor looms largest in interactive applications such as AI agents~\citep{yao2023react,cuadron2025danger}, where every extra thinking token delays the response to the user.

This is where the serving benefit of quantization can break, as quantized reasoning models can think longer on difficult questions, generating more tokens and offsetting the gains from cheaper decoding. Prior work has documented increased reasoning-token usage even when answer accuracy is preserved, in some cases making the quantized model slower end-to-end than its full-precision counterpart~\citep{lian2026quantization}. Quantized models also select continuation markers such as ``Wait'' more often at uncertain decoding positions~\citep{lotfi2026quantized}, resulting in longer and less terminating traces. Quantization lowers the cost of each token but may push the model to generate more of them, so lower compute cost per token need not translate into a comparable reduction in end-to-end latency. We call this problem \emph{speedup dilution}.

\begin{figure}[t]
  \centering
  \includegraphics[width=\linewidth]{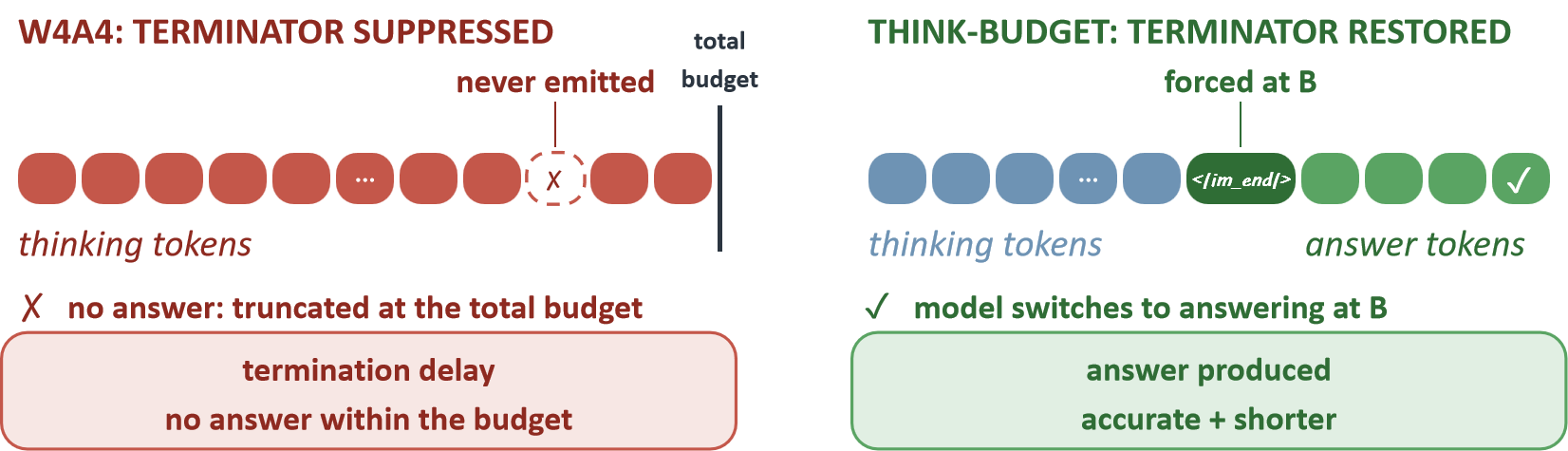}
  \caption{\textbf{Overview.} Left: A quantized model may continue reasoning without emitting the thinking terminator, adding decoding steps that dilute the speedup. Right: Think-Budget supplies the terminator at a preset thinking budget so the model can proceed to answering.}
  \label{fig:overview}
\end{figure}

Longer reasoning does not necessarily mean more careful reasoning. In quantized responses, the transition from thinking to answering is often made late, which inflates the trace. Responses whose transitions keep being missed reach the generation budget and are truncated before they can answer. A study of 2-bit Qwen3 models reported reasoning traces that never emitted the terminator before the budget~\citep{alimaskina2026extreme}. We call this \emph{termination delay}, where thinking continues past the point at which it would switch to answering at higher precision. This differs from reaching the answer phase and giving an incorrect answer.

Prior work addresses long reasoning along three lines. Training-based methods shorten reasoning at its source. \citet{chen2024not} construct shorter training traces by retaining reasoning up to an early correct solution, and \citet{sun2024length} optimize a length-aware reward, but both require retraining the model. Prompt- and decoding-based methods act without touching the weights, where \citet{han2024token} estimates a per-problem token budget and includes it in the prompt and \citet{lotfi2026quantized} penalizes the logits of continuation markers during decoding. Both soften rather than force the switch, so reasoning may still run to the generation budget. Rescue-based methods detect failure after it occurs, where \citet{alimaskina2026extreme} monitors traces for repetition and commits to an earlier answer on detection. Yet a response can fail to terminate without repeating anything, in which case the rescue never fires.

For responses at risk of exhausting the generation budget while still thinking, the goal is to switch to answering before truncation. But responses that finish thinking below the budget may still contain unnecessary rechecking. We address these two cases with complementary controls, \emph{Think-Budget + No-Rep} (\textbf{TN}). Inspired by budget forcing~\citep{muennighoff2025s1}, Think-Budget forces the transition to answering if the model is still thinking at a preset thinking budget. No-Rep prompts the model to answer directly once it reaches a conclusion.

We make three contributions:

\begin{itemize}

  \item \textbf{A mechanism analysis of termination delay.} We show that quantization delays the thinking-to-answer transition by suppressing the terminator, which truncated responses confirm. At truncation, the terminator ranks outside the top-$k$ candidates.

  \item \textbf{A two-stage recipe, Think-Budget + No-Rep.} A logit processor that forces the terminator at a preset thinking budget and a prompt that removes rechecking below it, neither of which requires retraining or a difficulty classifier.

  \item \textbf{An experimental evaluation across two model families.} The recipe consistently shortens reasoning while maintaining or improving accuracy. TN cuts mean output length by 23.6\% on Qwen3.6-27B GPQA (162$\to$173 of 198 correct) and by 43.4\% on DeepSeek-V4-Flash AIME, with estimated decoding speedups up to 76.7\%.
\end{itemize}

\begin{figure}[t]
  \centering
  \includegraphics[width=0.92\linewidth]{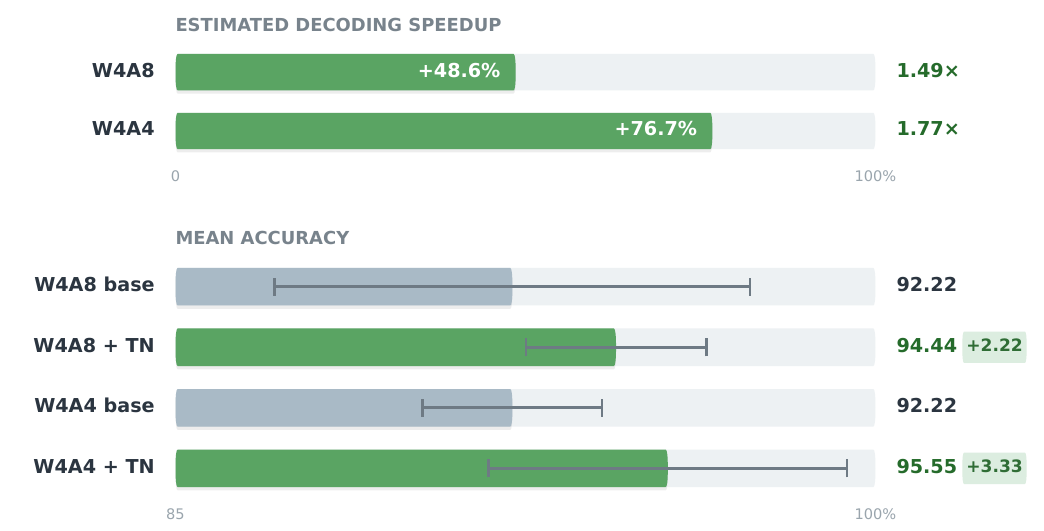}
  \caption{\textbf{Speed restored, accuracy raised.} AIME2026 on DeepSeek-V4-Flash, with our recipe Think-Budget + No-Rep. Top: estimated decoding speedup of TN over the same-build quantized baseline. Bottom: mean accuracy with and without TN. The shaded halo spans $\pm$1 standard deviation over three runs, and badges give the accuracy gain over the corresponding baseline.}
  \label{fig:dsv4gain}
\end{figure}

%% file: artifact.tex
\section{The Speedup Dilution Problem}
\label{sec:artifact}

Quantization can reduce the cost of each decoding step, but it can also increase the number of steps required to generate a response. In reasoning models, low-bit quantization can increase the number of thinking tokens even when answer accuracy is unchanged~\citep{lian2026quantization}.These extra steps offset part of the speedup that cheaper decoding would otherwise deliver. We refer to this erosion of the expected speedup as \emph{speedup dilution}.

\subsection{Problem Formalization}

Consider a single request. Let $p$ be the prompt length and $\ell$ the total number of generated tokens, counting both thinking and answering tokens. For each precision $q\in\{\mathrm{high},\mathrm{low}\}$, let $c_q(n)$ denote the wall-clock time to decode one token when the prefix contains $n$ tokens. We model the decoding time as
\begin{equation}
T_q(p,\ell) = \sum_{j=0}^{\ell-1} c_q(p+j),
\label{eq:latency-model}
\end{equation}
This model covers only the decode loop, since the response length affects decoding time but not prefill time. The function $c_q$ characterizes a particular serving setup rather than a universal hardware constant. In particular, a longer prefix increases attention computation and KV-cache reads, so treating every generated token as equally costly can understate the cost of a long response.

To isolate the effect of a longer response, hold $p$ fixed. For the same request, suppose the high-precision run generates $\ell_h$ tokens and the low-precision run generates $\ell_l>\ell_h$. The same argument applies to any two runs of a request that differ in response length, not only to high-versus-low precision. Define the matched-length speedup and the speedup after the response grows as
\begin{equation}
\begin{aligned}
S_{\mathrm{matched}} &= \frac{T_{\mathrm{high}}(p,\ell_h)}
                              {T_{\mathrm{low}}(p,\ell_h)}, \\
S_{\mathrm{longer}} &= \frac{T_{\mathrm{high}}(p,\ell_h)}
                             {T_{\mathrm{low}}(p,\ell_l)}.
\end{aligned}
\label{eq:dilution-speedups}
\end{equation}
The matched-length speedup serves as an idealized reference in which quantization changes the cost of inference without changing the response length. Let $d=\ell_l-\ell_h$ be the number of additional tokens. The resulting increase in low-precision decoding time is
\begin{equation}
\Delta T_{\mathrm{low}} = \sum_{j=0}^{d-1} c_{\mathrm{low}}(p+\ell_h+j),
\label{eq:extra-thinking-cost}
\end{equation}
the cost of decoding the $d$ extra tokens. Even when each decoding step has the same cost, these extra steps add to the total decoding time. The fraction of the matched-length speedup retained is therefore
\begin{equation}
\frac{S_{\mathrm{longer}}}{S_{\mathrm{matched}}} =
\frac{1}{1+\Delta T_{\mathrm{low}}/T_{\mathrm{low}}(p,\ell_h)}.
\label{eq:dilution-factor}
\end{equation}
For a fixed prompt, any increase in response length lowers the speedup relative to the matched-length reference. The extent of this dilution depends on the serving setup: the more time each step saves and the more the trace is lengthened, the larger the share of that saving is eroded. In actual runs, thinking and answer lengths can both change. $\ell$ denotes only their sum, and it is this total that determines decoding time.

In reality the per-token cost is not constant. $c_q(n)$ grows monotonically with the prefix length, since each additional token is decoded against a longer context. To keep the analysis tractable, we evaluate \cref{eq:dilution-factor} under a constant per-token cost, $c_q(n)\equiv c_q$. The dilution ratio then reduces to
\begin{equation}
\frac{S_{\mathrm{longer}}}{S_{\mathrm{matched}}}=\frac{\ell_h}{\ell_l},
\label{eq:constant-cost}
\end{equation}
that is, the dilution is exactly the inverse ratio of the two response lengths. The same identity applies whenever two runs of a request differ only in response length, including two decoding recipes at the same precision, the comparison used in \cref{sec:experiments}. Since the removed tokens are the ones decoded against the longest prefixes, which are the most expensive, the length-based estimate lower-bounds the true decoding-time gain.

\subsection{Thinking-Length Inflation and Termination Delay}

Difficult questions often require longer reasoning even before quantization. If quantization further extends an already long trace, it adds decoding steps and makes later tokens more costly to generate, since each is decoded against a longer context. Because decoding cost accrues token by token, a few very long responses can dominate the total, and the extra cost concentrates in the long tail.

We hypothesize that termination delay drives much of the pronounced length inflation in the long tail. If quantization makes the thinking terminator less likely to be emitted at the positions where a transition should occur, the model keeps reasoning past its natural stopping point. Under a finite total budget, responses that repeatedly miss this transition are truncated before they can answer. \Cref{sec:mechanism} examines this mechanism.

Beyond the long tail, reasoning that ends naturally within the total budget can still contain unnecessary steps. For instance, even on relatively easy questions a model may keep producing further solutions after it has already found a correct one~\citep{chen2024not}. A length cap cannot remove these extra steps if it never takes effect. \Cref{sec:method} combines a decoding mechanism that bounds prolonged thinking with a prompt that discourages unnecessary rechecking.

%% file: mechanism.tex
\section{Delayed Thinking Termination}
\label{sec:mechanism}

\begin{figure}[t]
  \centering
  \includegraphics[width=0.85\linewidth]{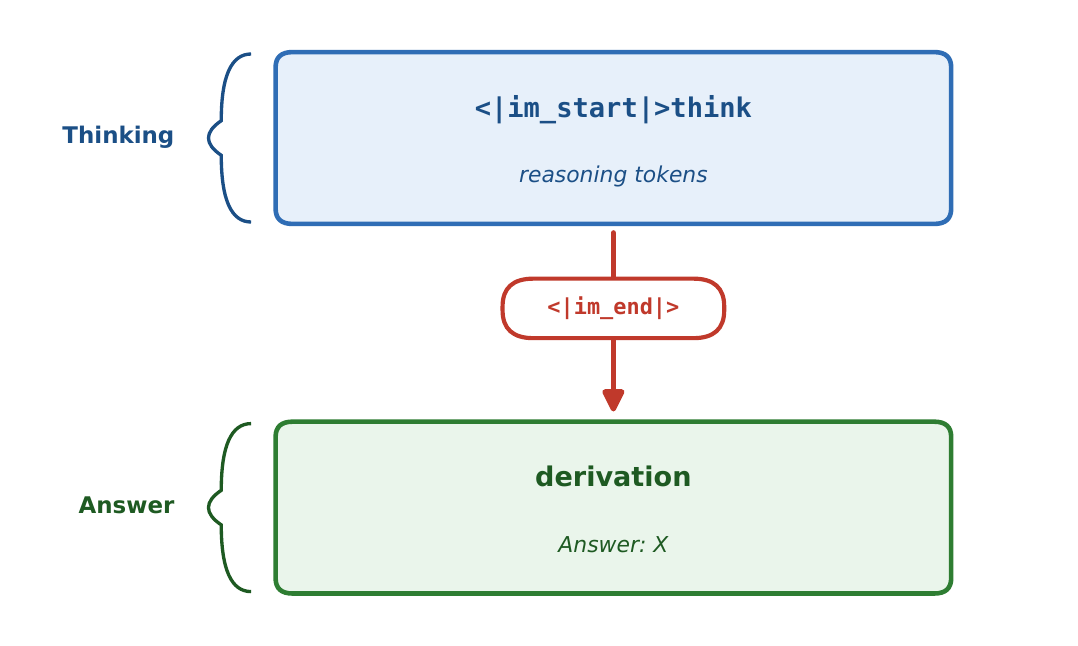}
  \caption{The thinking terminator marks the transition from the thinking phase to the answer phase.}
  \label{fig:hybrid}
\end{figure}

A hybrid-thinking model first generates reasoning tokens and then produces a final answer. A model-specific token marks the transition between the two phases (\cref{fig:hybrid}). We call it the \emph{thinking terminator}. In our setting, Qwen3.6 uses \tend{}, while DeepSeek-V4 uses \texttt{</think>}. Both tokens play the same structural role. We use \tend{} as the running example.

\subsection{Missing the Transition to Answering}

At a position where the model would switch to answering, it may instead emit a continuation token rather than the thinking terminator, so the transition is missed and thinking continues. We study this as \emph{termination delay}: In the quantized model, thinking runs past the point where the switch would occur at higher precision. If transitions keep being missed, the response reaches the generation budget and is truncated before answering. \citet{choi2026rtaq} reported that, in mixture-of-experts models with near-2-bit weight quantization, quantized responses were truncated before the terminator token was emitted. Prolonged reasoning does not necessarily take the form of a repetition loop: the model may continue to generate novel reasoning content without ever transitioning to answer generation.

\subsection{Sensitivity of Termination Decisions to Perturbations}
\label{sec:sensitivity}

\paragraph{Margin at the decoding boundary.} Whether the terminator can be selected at a given step is a question of rank: under greedy decoding it must be the highest-scoring token, and under top-$k$ sampling it must fall within the $k$ highest-scoring candidates. This gives a principled account of \emph{why the terminator, of all tokens, is the fragile one}. At an ordinary reasoning position the model is confident about the next token, so the terminator sits far from the top-$k$ boundary and a small perturbation does not change its rank. The decision to stop thinking is different: the model must choose between ending the trace and continuing it, two plausible continuations with comparable scores. The terminator therefore competes in a \emph{near-tie} at exactly the position where the switch should happen, and its margin to the boundary is small. Quantization perturbs the logits. A perturbation that would be harmless at a confident position only needs to flip this small margin to push the terminator out of the candidate set. What matters is the change relative to the threshold, not the direction of change in the terminator's own logit alone. Lowering the terminator token's selection probability at positions where the reasoning-to-answer transition can occur delays that switch. If a perturbation moves it beyond the eligibility boundary, reasoning keeps running until the token budget is exhausted, and the response is cut off there.

Two compounding effects amplify this. First, the perturbation is specific to low precision: high-precision activations are not quantized, so they carry no estimation error. W4A4, by contrast, must estimate activation-quantization parameters from calibration samples. Moreover, because the position immediately preceding the transition to answering is a single point in an otherwise long trace, it may receive far less coverage from calibration samples than ordinary reasoning positions do~\citep{ruan2026recap}. Second, a missed transition changes the prefix that conditions every subsequent prediction, so the model continues to reason on a trajectory that may never reaches the decision point again, this self-conditioning can keep the terminator out of contention even where its intrinsic margin would have been positive~\citep{muennighoff2025s1}.

We further examine the terminator's rank at the truncation boundary. On the GPQA truncated samples---responses that reached the generation budget without switching to answering---\tend\ ranks $>20$ (outside the top-$k$ horizon) in all 9 cases, whereas on naturally terminating responses it ranks 1 (\cref{tab:rank}). At the decision boundary where the model should switch to answering, the terminator has been pushed out of the candidate set. Consistent with the near-tie account, \citet{lotfi2026quantized} report that, on matched reasoning prefixes, the divergence between quantized and higher-precision next-token distributions is larger at positions where the higher-precision model is less confident. The largest perturbation occurs precisely where the margin is smallest.

\begin{table}[h]
\centering\small
\setlength{\tabcolsep}{4pt}
\begin{tabular}{@{}lcc@{}}
\toprule
Sample & Type & \tend\ rank \\
\midrule
185 & truncated & $>20$ \\
127 & truncated & $>20$ \\
71  & truncated & $>20$ \\
48  & truncated & $>20$ \\
99  & truncated & $>20$ \\
168 & truncated & $>20$ \\
90  & truncated & $>20$ \\
12  & truncated & $>20$ \\
139 & truncated & $>20$ \\
\midrule
0   & natural terminator & \textbf{1} \\
3   & natural terminator & \textbf{1} \\
\bottomrule
\end{tabular}
\caption{The rank of \tend\ at the truncation boundary. On all 9 truncated responses, the terminator ranks outside the top-$k$ horizon ($k{=}20$). On naturally terminating responses, it ranks 1. This is the rank signature predicted by the margin account.}
\label{tab:rank}
\end{table}

If the model is still reasoning at a preset thinking budget, forcing the thinking terminator gives it an opportunity to answer. \Cref{sec:method} implements this intervention as Think-Budget.

%% file: method.tex
\section{Think-Budget + No-Rep: A Two-Stage Recipe}
\label{sec:method}

We combine two complementary controls, \emph{Think-Budget + No-Rep} (\textbf{TN}). Think-Budget is a decoding-time safeguard: when the model is still reasoning at a preset budget, it forces a switch to answering rather than truncating the whole response. Yet the model may recheck or restate a conclusion it has already drawn and still finish within the budget, in which case Think-Budget never triggers. We therefore append a No-Rep instruction to the prompt, asking the model to answer directly once it reaches a conclusion.

\subsection{Think-Budget: Formalization}

Let $e$ denote the model-specific thinking terminator, $B$ the thinking-token budget, and $b_t$ the number of thinking tokens already generated when step $t$ begins. Let $s_t$ indicate that the request is in its thinking phase, and let $z_t(v)$ be the unmodified logit of token $v$. The rule is
\begin{equation}
 z'_t(v) =
 \begin{cases}
 z_t(v), & \text{if } \neg s_t \text{ or } b_t<B, \\
 0, & \text{if } s_t,\ b_t\geq B,\ v=e, \\
 -\infty, & \text{if } s_t,\ b_t\geq B,\ v\ne e.
 \end{cases}
\label{eq:tb}
\end{equation}
The thinking-token counter counts only tokens generated during reasoning; prompt tokens and the delimiter are excluded. Once $B$ such tokens have been generated and the model is still in the reasoning phase, the next token is forced to be the terminator $e$. After it is emitted, the model enters the answer phase and normal decoding resumes. The thinking budget therefore bounds a single phase, not the entire response.

\begin{proposition}[No intervention before the budget]
With the same prompt and decoding conditions, Think-Budget leaves the next-token distribution unchanged until the thinking budget is reached. If the unmodified run emits the terminator before the forcing rule would be applied, Think-Budget does not alter any logits in that run.
\end{proposition}

\noindent In this case, the first branch applies at every step before the natural transition, and it applies again throughout the answer phase. This is a property of the decoding rule itself, not a guarantee about the quality of answers for requests that exhaust the budget. Nor does it imply identical outputs across runs that differ in sampling draws or in the scheduling of numerical operations.

\subsection{Think-Budget: Implementation}

We implement the rule in a vLLM logit processor. The processor keeps per-request state recording whether the reasoning phase is active and how many thinking tokens it has emitted. The core logic is as follows.

\begin{verbatim}
if in_thinking and n_thinking >= B:
    logits[:] = -inf
    logits[think_end_id] = 0
\end{verbatim}

Once the terminator is emitted, the request is marked as entering the answer phase and the processor stops applying the logit mask. The serving configuration must treat the thinking terminator as a phase delimiter rather than as a stop condition for the entire request. It must also reserve room, within the overall generation limit, for this delimiter and the answer. We denote the answer budget by $a_b$ and configure it separately from $B$.

\subsection{No-Rep: A Prompt for Responses Below the Budget}

 Thinking-Budget does not affect a response that terminates on its own before thinking-token budget is reached. This covers short, easy requests in which the model could answer promptly but instead spends tokens revisiting a conclusion it has already reached. No-Rep targets exactly this behavior by appending the following instruction to the prompt:

\begin{quote}
Do not re-check, re-verify, or reconsider your reasoning.\par
Do not write phrases like ``Wait'', ``Let me check again'', or ``Maybe''.\par
Once you reach a conclusion, state the answer immediately.
\end{quote}

This instruction imposes no length limit and suppresses no tokens at decoding time. It helps when the remaining checks contribute little, but it applies to every request and can also change how the model approaches harder problems. A hard problem may genuinely need to revisit an intermediate result, and asking for a direct answer may discourage a useful check or reroute the reasoning path without shortening it.

\paragraph{Remark (Limitations of No-Rep alone).} On GPQA with W4A4, No-Rep alone reduced the average token count, but some responses still exhausted the generation budget, and the number of correct answers fell from 162 to 161 (\cref{sec:experiments-greedy}). Thus, shorter outputs on average did not eliminate budget exhaustion in the tail.

\subsection{How the Two Controls Work Together}

Each request carries the same No-Rep instruction in its prompt. A straightforward request can reach a conclusion and answer sooner. If it closes its thinking phase before $B$ is reached, Think-Budget does nothing. A harder request may keep thinking up to $B$. If it is still thinking when it reaches $B$ despite the instruction, Think-Budget supplies the terminator and lets it request draw on the answer budget. Thus Think-Budget covers the long responses that the prompt does not resolve, while No-Rep covers avoidable work in the shorter responses that Think-Budget cannot reach.

The two controls act at different points in generation rather than on two preassigned sets of requests. No-Rep changes which requests reach the budget threshold, whereas Think-Budget cannot repair wrong answers that No-Rep causes below that threshold. The combined recipe therefore addresses both sources of avoidable length without requiring a difficulty classifier, but its net effect on accuracy must be verified against each component alone.

\subsection{Choosing the Budget}

A small $B$ reduces more thinking but risks interrupting useful reasoning, while a large $B$ leaves more room to solve hard problems but lets more of the long-tailed responses remain. We choose $B$ and $a_b$ together so that the served model has room to think and still time to answer. A practical approach is to compare accuracy, thinking length, answer length, and budget-exhaustion rate across candidate values under the intended prompt and workload. Natural stopping lengths can guide the initial range, but a percentile of such lengths is no guarantee of accuracy.

%% file: experiments.tex
\section{Experiments}
\label{sec:experiments}

\paragraph{Setup.} We have evaluated two model families. \textbf{Qwen3.6-27B} (\cref{sec:experiments-greedy}), a hybrid-thinking model, is served with vLLM~\citep{kwon2023vllm} (v1 engine) on Ascend NPUs. We compare BF16 original (52 GB) vs.\ W4A4 quantization with identical prompts, tokenizers, and budgets. \textbf{DeepSeek-V4-Flash} (\cref{sec:experiments-sampling}) is evaluated as the official W4A8 release versus the aggressive W4A4 build, serving as an out-of-family replication.

\paragraph{Tasks.} GPQA Diamond~\citep{rein2023gpqa} (198 multiple-choice questions) is used for the Qwen diagnosis and for the cross-model evaluation. AIME2026 (30 problems) tests longer mathematical reasoning traces, while MMLU and MMLU-Pro are used to evaluate tasks with shorter reasoning traces.

\paragraph{Decoding recipes.} For the Qwen diagnosis, we use greedy decoding ($T=0$) to avoid sampling variability and compare the configurations on the same set of questions. For DeepSeek-V4-Flash, we use its official sampling settings ($T=0.6$, top-$p=0.95$, top-$k=20$). The number of runs per configuration is reported in \cref{sec:experiments-sampling}.

\paragraph{Reproducibility caveat.} Greedy decoding on our serving stack is not bitwise reproducible across runs: changes in batch composition and scheduling can perturb logits and flip the selection among near-tied tokens. We compare runs per question, and we use the forced emission of \tend{} at the thinking-token budget to identify the cases in which Think-Budget intervenes. This locates the intervention events but does not control for differences in the token-level trajectories before intervention.

\Cref{sec:experiments-greedy} examines termination delay and the effect of intervention on Qwen3.6-27B using greedy decoding on GPQA. \Cref{sec:experiments-sampling} evaluates DeepSeek-V4-Flash on GPQA and AIME under its official decoding settings and examines shorter reasoning tasks on MMLU and MMLU-Pro.

\subsection{Controlled Diagnosis on Qwen3.6-27B: Greedy GPQA}
\label{sec:experiments-greedy}

\begin{table}[t]
\centering
\small
\setlength{\tabcolsep}{4pt}
\begin{tabular}{@{}lccc@{}}
\toprule
Arm & \begin{tabular}[c]{@{}c@{}}Has\\ \tend\end{tabular} & \begin{tabular}[c]{@{}c@{}}No\\ \tend\end{tabular} & Answer \\
\midrule
BF16 + base      & 198/198 & 0 & 198/198 \\
W4A4 + base      & 190/198 & 8 & 190/190 \\
\bottomrule
\end{tabular}
\caption{Missing thinking terminators and truncation before answering (GPQA, 32k total budget, greedy decoding). ``Answer'' means that the model produces an answer after \tend{}, and it does not indicate correctness.}
\label{tab:noend}
\end{table}

\begin{table}[t]
\centering
\small
\setlength{\tabcolsep}{5pt}
\begin{tabular}{llccc}
\toprule
Precision & Configuration & Acc. & Avg.\ tok & vs.\ BF16 \\
\midrule
BF16 & base      & 172/198 & 7{,}068 & --- \\
     & + No-Rep   & 170/198 & 7{,}446 & +5.3\% \\
     & + TN & 172/198 & 7{,}101 & +0.5\% \\
\midrule
W4A4 & base      & 162/198 & 9{,}924 & +40.4\% \\
     & + No-Rep   & 161/198 & 8{,}818 & +24.7\% \\
     & \textbf{+ TN} & \textbf{173/198} & \textbf{7{,}578} & \textbf{+7.2\%} \\
\bottomrule
\end{tabular}
\caption{TN (Think-Budget + No-Rep) on GPQA (greedy, 32k total budget with $B{=}16$k thinking budget. The remainder is available for answering). The W4A4 length gap over BF16 shrinks from +40.4\% to +7.2\%, while accuracy crosses the BF16 baseline.}
\label{tab:gpqa}
\end{table}

\begin{figure}[t]
  \centering
  \includegraphics[width=\linewidth]{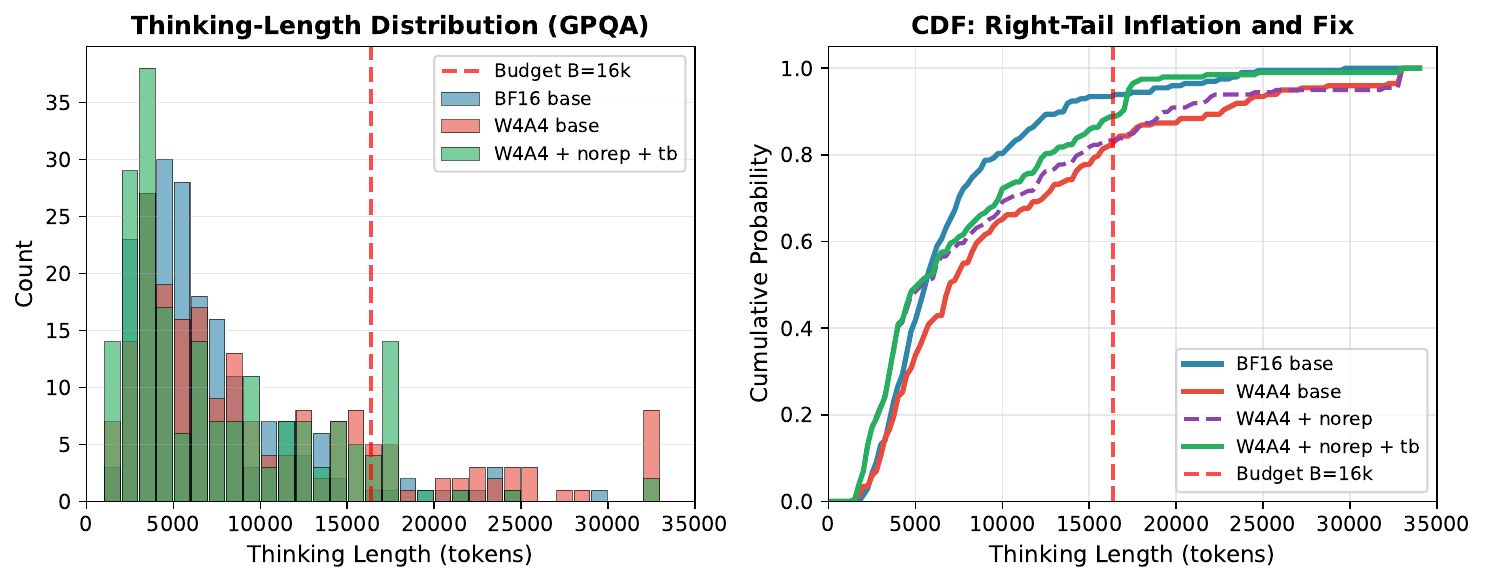}
  \caption{Thinking-length distribution on GPQA (greedy). W4A4 base (red) has a heavier right tail, with 8 samples truncated at the 32k total budget. TN (green) restores a BF16-like (blue) profile. The right panel adds No-Rep alone (purple, dashed): below $B{=}16$k it tracks TN, but without tb the right tail survives.}
  \label{fig:length}
\end{figure}

\paragraph{Missing terminators and truncation before answering.} In GPQA with greedy decoding and a 32k generation budget (\cref{tab:noend}), all eight baseline responses of W4A4 without a thinking terminator are truncated before answering. The other 190 responses produce an answer, of which 162 are correct. The BF16 baseline reaches the answer phase on all 198 questions and answers 172 correctly.

\paragraph{Terminator rank at truncation.} In the W4A4 + No-Rep configuration, the thinking terminator ranks outside the top 20 at truncation in all nine truncated responses.

\paragraph{Effect of adding Think-Budget.} Adding Think-Budget to No-Rep (16k thinking-token budget and 16k answer budget) increases the number of correct answers from 161 to 173 out of 198, compared with 172 for the BF16 baseline. Mean output length falls by a further 14\%, from 8{,}818 to 7{,}578 tokens (\cref{tab:gpqa}). Among the questions for which the Think-Budget triggeres, 10 change from incorrect to correct and one changes from correct to incorrect, for a net gain of nine correct answers in that subset. The net gain across all questions is 12.

\paragraph{Complementary effects on the length distribution.} \Cref{fig:length} shows how the interventions affect the distribution around the 16k thinking-token budget.

\begin{table*}[t]
\centering
\small
\setlength{\tabcolsep}{8pt}
\begin{tabular}{llccccccc}
\toprule
Build & Method & \multicolumn{2}{c}{Acc.\ (\%)} & \multicolumn{2}{c}{Tokens} & \multicolumn{3}{c}{Mean} \\
\cmidrule(lr){3-4}\cmidrule(lr){5-6}\cmidrule(lr){7-9}
 & & R1 & R2 & R1 & R2 & Acc. & Tok. & \shortstack{Decode\\ speedup} \\
\midrule
\multicolumn{9}{l}{\emph{48k total budget, $B{=}36$k}} \\
\midrule
W4A8 & base & 88.38 & 87.37 & 7{,}694 & 8{,}328 & 87.88 & 8{,}011 & -- \\
 & + TN & 90.40 & 90.40 & 6{,}962 & 6{,}668 & 90.40 \textcolor{red}{\scriptsize+2.53} & 6{,}815 \textcolor{red}{\scriptsize$-14.9\%$} & \textcolor{red}{\scriptsize$+17.5\%$} \\
\midrule
W4A4 & base & 87.37 & 86.36 & 8{,}231 & 8{,}505 & 86.87 & 8{,}368 & -- \\
 & + TN & 89.39 & 90.91 & 6{,}882 & 6{,}213 & 90.15 \textcolor{red}{\scriptsize+3.28} & 6{,}548 \textcolor{red}{\scriptsize$-21.8\%$} & \textcolor{red}{\scriptsize$+27.8\%$} \\
\midrule
\multicolumn{9}{l}{\emph{32k total budget, $B{=}16$k}} \\
\midrule
W4A8 & base & 86.87 & 85.35 & 6{,}840 & 7{,}322 & 86.11 & 7{,}081 & -- \\
 & + TN & 85.86 & 86.36 & 5{,}057 & 4{,}886 & 86.11 \textcolor{red}{\scriptsize+0.00} & 4{,}972 \textcolor{red}{\scriptsize$-29.8\%$} & \textcolor{red}{\scriptsize$+42.4\%$} \\
\midrule
W4A4 & base & 84.85 & 84.34 & 7{,}174 & 7{,}549 & 84.60 & 7{,}362 & -- \\
 & + TN & 86.87 & 85.35 & 4{,}828 & 5{,}070 & 86.11 \textcolor{red}{\scriptsize+1.52} & 4{,}949 \textcolor{red}{\scriptsize$-32.8\%$} & \textcolor{red}{\scriptsize$+48.7\%$} \\
\bottomrule
\end{tabular}
\caption{GPQA on DeepSeek-V4-Flash (official decoding, two runs per configuration). ``Tokens'' denotes mean output tokens per question in each run. At both budget settings, TN shortens mean outputs while maintaining or improving accuracy relative to the corresponding baseline. The tighter configuration yields larger estimated decoding speed gains but lower absolute accuracy.}
\label{tab:dsv4gpqa}
\end{table*}

\begin{table*}[t]
\centering
\small
\setlength{\tabcolsep}{6pt}
\begin{tabular}{llcccccccccc}
\toprule
Build & Method & \multicolumn{3}{c}{Acc.\ (\%)} & \multicolumn{3}{c}{Tokens} & \multicolumn{3}{c}{Mean} \\
\cmidrule(lr){3-5}\cmidrule(lr){6-8}\cmidrule(lr){9-11}
 & & R1 & R2 & R3 & R1 & R2 & R3 & Acc. & Tok. & \shortstack{Decode\\ speedup} \\
\midrule
W4A8 & base & 96.67 & 86.67 & 93.33 & 12{,}228 & 13{,}972 & 13{,}691 & 92.22 & 13{,}297 & -- \\
 & + TN & 96.67 & 93.33 & 93.33 & 7{,}786 & 9{,}940 & 9{,}114 & 94.44 \textcolor{red}{\scriptsize+2.22} & 8{,}947 \textcolor{red}{\scriptsize$-32.7\%$} & \textcolor{red}{\scriptsize$+48.6\%$} \\
\midrule
W4A4 & base & 93.33 & 90.00 & 93.33 & 19{,}236 & 16{,}330 & 17{,}450 & 92.22 & 17{,}672 & -- \\
 & + TN & 93.33 & 93.33 & 100.00 & 12{,}726 & 9{,}238 & 8{,}061 & 95.55 \textcolor{red}{\scriptsize+3.33} & 10{,}009 \textcolor{red}{\scriptsize$-43.4\%$} & \textcolor{red}{\scriptsize$+76.7\%$} \\
\bottomrule
\end{tabular}
\caption{AIME2026 on DeepSeek-V4-Flash (official decoding, three runs per configuration, 64k total budget with $B{=}48$k thinking-token budget). ``Tokens'' denotes mean output tokens per question in each run, and ``Mean'' averages the three runs. The W4A4 baseline matches the W4A8 baseline in mean accuracy and generates about 2{,}400--7{,}000 more tokens per question on average across the three runs.}
\label{tab:dsv4aime}
\end{table*}

Below 16k, Think-Budget does not trigger. In the 176 responses that finish below 16k with both controls, 163 match the output length under No-Rep alone.The remaining 13 differ in length even though Think-Budget did not intervene in those responses. 11 finish earlier in the combined run. This is consistent with run-to-run variation. Compared with the W4A4 baseline, No-Rep alone increases the number of responses in the 1--3k bin from 21 to 44, reduces the number in the 4--6k bin, and lowers mean output length from 9{,}924 to 8{,}818 tokens.

In the tail above 16k, Think-Budget is the main control: both configurations use the same No-Rep prompt, and Think-Budget directly intervenes when a response is still reasoning at the threshold. With No-Rep alone, 9 responses are truncated at the 32k total budget, compared with 8 under the W4A4 baseline, a difference of a single response. Adding Think-Budget reduces the truncation count from nine to two and further lowers mean output length to 7{,}578 tokens. The number of responses in the 17--18k bin rises from five to 14, reflecting responses that switch to answering at the thinking budget and then generate answer tokens. Thus No-Rep shortens outputs overall, whereas adding Think-Budget primarily curtails the long tail.

\paragraph{Estimated decoding speedup.} Relative to the W4A4 baseline, Think-Budget + No-Rep reduces mean output length by 23.6\%, from 9{,}924 to 7{,}578 tokens per question (1.96M to 1.50M tokens in total), while the number of correct answers rises from 162 to 173 out of 198. Assuming constant decoding cost per token, this corresponds to an estimated 1.31$\times$ decoding speedup. Relative to No-Rep alone, adding Think-Budget reduces output length by a further 14\%, corresponding to an estimated 1.16$\times$ decoding speedup under the same assumption. These estimates are based on token counts rather than end-to-end timing measurements.

\subsection{Cross-Model Validation on DeepSeek-V4-Flash}
\label{sec:experiments-sampling}

\paragraph{Setup.} We evaluate DeepSeek-V4-Flash in two builds that share the same MXFP4 routed experts (94.3\% of all weights) and differ chiefly in activation precision: the official mixed-precision release (FP8 shared experts, 8-bit activations; \emph{W4A8}) and an aggressive ModelSlim build with 4-bit activations (\emph{W4A4}). Both use the same prompts, tokenizer, and budgets---GPQA with a 48k total budget and AIME with 64k, and the identical No-Rep instruction as the Qwen experiments. Decoding follows the DeepSeek official recipe (T=0.6, top-$p$=0.95, top-$k$=20), each arm is run with 2 seeded repetitions on GPQA, 3 on AIME, and 1 on MMLU/MMLU-Pro (reported per table). Think-Budget uses $B{=}36$k on GPQA and $B{=}48$k on AIME ($0.75\times$ the total budget, the rest reserved for answering). A tighter GPQA configuration uses a 32k total budget with $B{=}16$k. We report accuracy using the official evaluators and mean output length in the model's own tokenizer. Speed is reported as the decode speedup implied by the length reduction (see table captions), which is comparable across the two build configurations whereas wall-clock timings are not (the base group runs under different serving parameters).

\paragraph{GPQA.} Under the 48k total budget, the W4A4 baseline scores 86.87\%, compared with 87.88\% for W4A8, and generates 4.5\% more tokens on average (8{,}368 vs.\ 8{,}011). This length increase is substantially smaller than the 32.9\% observed on AIME. The median length on GPQA is about 2.3k tokens, well below the 48k budget. With Think-Budget + No-Rep ($B{=}36$k), the accuracy rises to 90.40\% for W4A8 and 90.15\% for W4A4, while mean output length falls by 14.9\% and 21.8\%, respectively. Relative to the corresponding baselines, the estimated decoding speed gains are 17.5\% and 27.8\%. The tighter configuration (32k total budget, $B{=}16$k) yields larger estimated decoding speed gains (42.4\% and 48.7\%) but lower absolute accuracy than the 48k configuration.

\paragraph{AIME.} The W4A4 and W4A8 baselines achieve the same mean precision (92.22\%; \cref{tab:dsv4aime}), but W4A4 generates 32.9\% more tokens on average (17{,}672 vs.\ 13{,}297). The median increases from 7{,}133 to 9{,}089 tokens (+27.4\%). In the three paired runs, W4A4 respectively generates longer outputs on 23, 18, and 21 of the 30 questions. The equal accuracy thus masks a difference in generation cost. With Think-Budget + No-Rep ($B{=}48$k), W4A4 generates 43.4\% fewer tokens than its baseline (10{,}009 vs.\ 17{,}672), and accuracy rose from 92.22\% to 95.55\%. The estimated decoding speed gain is 76.7\%. W4A8 also benefit relative to its own baseline: mean output length falls by 32.7\%, the accuracy reached 94.44\%, and the estimated decoding speed gain is 48.6\%. W4A4 with both controls also generates 24.7\% fewer tokens than the untreated W4A8 baseline (10{,}009 vs.\ 13{,}297), with higher accuracy (95.55\% vs.\ 92.22\%).

\paragraph{MMLU and MMLU-Pro.} On these shorter multiple-choice tasks (4k total budget, $B{=}3$k), the W4A4 and W4A8 baselines have similar accuracy: 92.20\% vs.\ 92.60\% on MMLU and 79.71\% vs.\ 80.29\% on MMLU-Pro. In the reported runs, Think-Budget + No-Rep shortens mean outputs by 19--25\% for both builds across the two benchmarks (estimated decoding speed gains of 23.5--33.8\%). Accuracy improve by 0.6--0.7 percentage points on MMLU and 3.7--4.2 points on MMLU-Pro (\cref{tab:dsv4mmlu}).

\begin{table}[t]
\centering
\small
\setlength{\tabcolsep}{6pt}
\begin{tabular}{llccc}
\toprule
Build & Method & Acc.\ (\%) & Tokens & \shortstack{Decode\\ speedup} \\
\midrule
\multicolumn{5}{l}{\emph{MMLU (1000 problems, 4k total budget, $B{=}3$k)}} \\
\midrule
W4A8 & base & 92.60 & 410 & -- \\
 & + TN & 93.30 \textcolor{red}{\scriptsize+0.70} & 332 \textcolor{red}{\scriptsize$-19.0\%$} & \textcolor{red}{\scriptsize$+23.5\%$} \\
\midrule
W4A4 & base & 92.20 & 451 & -- \\
 & + TN & 92.80 \textcolor{red}{\scriptsize+0.60} & 345 \textcolor{red}{\scriptsize$-23.5\%$} & \textcolor{red}{\scriptsize$+30.7\%$} \\
\midrule
\multicolumn{5}{l}{\emph{MMLU-Pro (700 problems, 4k total budget, $B{=}3$k)}} \\
\midrule
W4A8 & base & 80.29 & 878 & -- \\
 & + TN & 84.00 \textcolor{red}{\scriptsize+3.71} & 689 \textcolor{red}{\scriptsize$-21.5\%$} & \textcolor{red}{\scriptsize$+27.4\%$} \\
\midrule
W4A4 & base & 79.71 & 939 & -- \\
 & + TN & 83.86 \textcolor{red}{\scriptsize+4.15} & 702 \textcolor{red}{\scriptsize$-25.2\%$} & \textcolor{red}{\scriptsize$+33.8\%$} \\
\bottomrule
\end{tabular}
\caption{MMLU and MMLU-Pro on DeepSeek-V4-Flash (official decoding, one run per configuration). Some MMLU-Pro responses are truncated at the 4k budget. ``Tokens'' denotes mean output tokens per question.}
\label{tab:dsv4mmlu}
\end{table}

%% file: conclusion.tex
\section{Conclusion}
\label{sec:conclusion}

Low-bit quantization can reduce the cost of each decoding step, yet the resulting speedup can be diluted if the model generates more reasoning tokens. We characterize this effect against a matched-length reference and identify termination delay in the long tail: thinking that should have ended comes late, and responses whose transitions keep being missed are truncated before answering. This cost is distinct from answering incorrectly after the transition has been made. Think-Budget + No-Rep addresses both prolonged thinking and unnecessary rechecking without retraining or recalibrating the model, and works on two families: on GPQA (W4A4 Qwen3.6-27B), it cuts mean output by 23.6\% and lifts accuracy from 162 to 173 out of 198; on AIME (DeepSeek-V4-Flash), where W4A4 matches W4A8 in accuracy yet generates 32.9\% more tokens, it cuts mean output by 43.4\% with higher accuracy, for an estimated 77\% decoding speedup. Future work will study adaptive Think-Budget triggers that fire only on detected prolonged thinking, and extend Think-Budget to agent settings.